\documentclass[10pt,twocolumn,letterpaper]{article}

\usepackage[pagenumbers]{cvpr}

\usepackage{cuted} %

\usepackage{currfile} %

\usepackage{comment}

\usepackage{caption} %
\usepackage{wrapfig} %

\newcommand{\ms}[1]{{\color[RGB]{0,150,60}#1}}  %
\renewcommand{\ms}[1]{#1}  %

\AddToHook{package/hyperref/after}{%
  \pdfstringdefDisableCommands{\def\ms#1{#1}}%
}

\makeatletter
\patchcmd{\NAT@citexnum}
  {{\reset@font\bfseries?}}
  {{\reset@font\bfseries\textcolor{red}{\detokenize\expandafter{\@citeb}}}\ignorespaces}
  {}
  {\PackageWarning{preamble}{Could not patch natbib's undefined-citation output}}
\makeatother

\renewcommand{\paragraph}[1]{\vspace{.5em}\noindent\textbf{#1.}}

\usepackage{xspace}
\usepackage{tikz} %
\newcommand{\methodname}{CHOP\xspace}
\newcommand{\methodnamenet}{CHOPNet\xspace}

\usepackage{soul}
\setuldepth{foobar}

\usepackage{algorithm}
\usepackage{algpseudocode}
\definecolor{algcomment}{HTML}{20A0F0}
\algrenewcommand{\algorithmiccomment}[1]{\hfill\textcolor{algcomment}{\# #1}}

\newcommand{\SupplementaryMaterial}{\textcolor{supplementarypurple}{Supplementary Material}\xspace}
\definecolor{supplementarypurple}{rgb}{0.35,0.1,0.5}

\newsavebox{\resbox}

\newcommand{\inputMesh}{\mathcal{M}}
\newcommand{\treeNode}{v}
\newcommand{\partError}{\eta}
\newcommand{\partTolerance}{\tau}
\newcommand{\defaultTolerance}{0.012}  %
\DeclareRobustCommand{\stepnum}[1]{\raisebox{-0.2em}{\includegraphics[height=1.0em]{fig/stepnums/#1.pdf}}}  %

\newcommand{\atomTolerance}{\epsilon}
\newcommand{\partCount}{K}
\newcommand{\mergeTree}{T}
\newcommand{\partSet}{\mathcal{P}}
\newcommand{\visibilityField}{\phi}
\newcommand{\visibilityMap}{\textsc{VisibilityField}}
\newcommand{\atomSet}{\mathcal{A}}
\newcommand{\atomA}{a}
\newcommand{\atomB}{b}
\newcommand{\atomCount}{n}
\newcommand{\hierarchySize}{2\atomCount {-} 1}
\newcommand{\budgetCost}{f}
\newcommand{\leftChild}{\ell}
\newcommand{\rightChild}{r}
\newcommand{\treeRoot}{\mathrm{root}}
\newcommand{\pointFeature}{z}
\newcommand{\anchorPoint}{a}
\newcommand{\positivePoint}{p}
\newcommand{\negativeSet}{\mathcal{N}}
\newcommand{\fieldLoss}{\mathcal{L}}
\newcommand{\featureSimilarity}{s}
\newcommand{\halfWeight}{\tfrac{1}{2}}
\newcommand{\expBase}{e}
\newcommand{\numOne}{1}
\newcommand{\numTwo}{2}

\newcommand{\budgetEight}{8}
\newcommand{\budgetSixteen}{16}

\newcommand{\metricScale}{100}
\newcommand{\lowerIsBetter}{\downarrow}

\definecolor{linkblue}{rgb}{0.21,0.49,0.74}
\usepackage[pagebackref,breaklinks,colorlinks,allcolors=linkblue]{hyperref}

\title{{\LARGE {\methodname}} \\ Convex Hierarchies for Optimal Partitioning}

\author{Mehdi Safaee$^{1}$\qquad Andrea Tagliasacchi$^{2,3,4}$\qquad Leonid Sigal$^{1,5}$\\[4pt]
{\small $^{1}$University of British Columbia\quad $^{2}$Simon Fraser University\quad $^{3}$University of Toronto\quad $^{4}$Wayve Labs\quad $^{5}$Vector Institute}
}

\begin{document}
\maketitle
\begingroup
\preCutedStrip{\vskip -3em\relax}
\postCutedStrip{\vskip -1.2em\relax}
\begin{strip}
\centering
\raisebox{-0.5\height}{\includegraphics[width=0.5\linewidth, trim=16 27 29 16, clip]{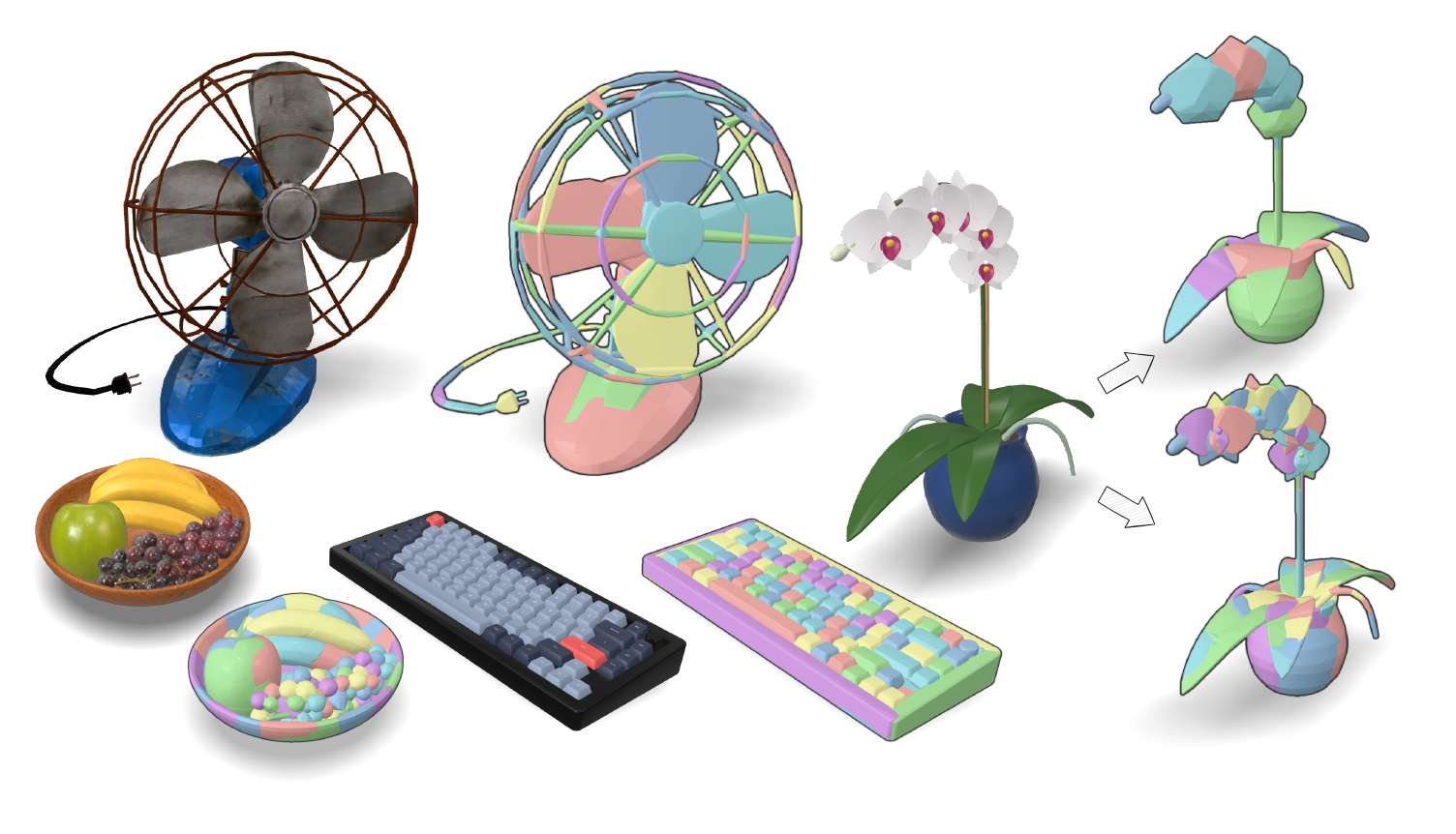}}
\hfill
\raisebox{-0.5\height}{\includegraphics[height=0.26\linewidth]{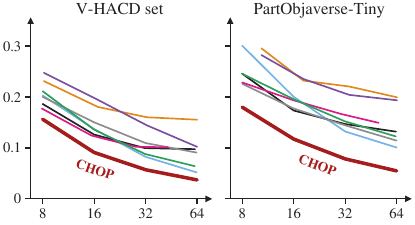}}
\captionsetup{hypcap=false}
\vspace{-1em}
\captionof{figure}{%
\textbf{Convex decomposition} -- Given an input mesh of an object, \methodname builds a hierarchy of convex parts at multiple resolutions. \ms{It then selects the requested number of parts from this hierarchy and spends them where the shape needs them most~(left).}
On two standard benchmarks~(right), \textcolor[HTML]{A51C1C}{\textbf{\methodname}} has the lowest mean worst-part concavity~(vertical, lower is better) at every number of parts~(horizontal), compared with \textcolor[HTML]{74B3E4}{\textbf{LCD}~\cite{lcd}}, \textcolor[HTML]{222222}{\textbf{CoACD}~\cite{coacd}}, \textcolor[HTML]{8C8C8C}{\textbf{V-HACD}~\cite{vhacd}}, \textcolor[HTML]{D81B87}{\textbf{VisACD}~\cite{fokin2026visacd}}, \textcolor[HTML]{E08A1E}{\textbf{HACD}~\cite{mamou2009simple}}, \textcolor[HTML]{7B4FA0}{\textbf{HCA}~\cite{attene2008hierarchical}}, and our network \textcolor[HTML]{2E9E5B}{\textbf{\methodnamenet}}.
}
\captionsetup{hypcap=true}
\label{fig:\currfilebase}%
\end{strip}
\endgroup

\begin{abstract}
Convex decomposition approximates a shape by a set of convex parts.
Every part costs simulation computation, so simulators require an optimized part budget.
Existing methods either stop at a concavity threshold or split greedily to meet a part budget, but neither strategy jointly optimizes how parts are allocated across the shape.
To address these shortcomings, we introduce~\methodname.
First, a visibility feature field guides a top-down break-up of the shape into a tractable number of convex atoms.
Merging these few atoms bottom-up by the convexity of their union is affordable and yields a hierarchy of candidate parts at every resolution.
Finally, a dynamic programming routine selects from this hierarchy the requested number of parts, placing parts where the shape needs them most.
On the V-HACD and PartObjaverse-Tiny benchmarks, \methodname has a lower worst-part concavity than all compared methods at each part count, by 23--46\% against the best prior learned method, with comparable or lower reconstruction error and without relying on annotated datasets.
We train \methodnamenet, the first network to decompose meshes directly into convex parts, on \methodname decompositions of over 86,000 shapes.
It runs in a fraction of a second per shape, with \ms{performance approaching that of} state-of-the-art methods.
\end{abstract}
    
\section{Introduction}
\label{sec:intro}

Physics simulation, games, and robotics represent an object's collision geometry as a set of convex parts, which makes collision detection fast and robust~\cite{gilbert1988fast}.
Convex decomposition constructs these parts from a mesh and is a standard step in preparing assets for simulation~\cite{vhacd,coacd}.

\setlength{\intextsep}{1pt}
\setlength{\columnsep}{4pt}
\begin{wrapfigure}[9]{r}{0.43\columnwidth}
\centering
\includegraphics[width=\linewidth]{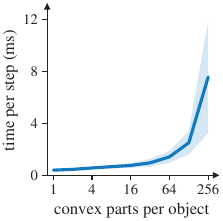}
\end{wrapfigure}

The number of parts is a computational budget, since each additional part increases the cost of collision detection at every simulation step.
We illustrate this cost in Genesis~\cite{genesis2024} by simulating 16 copies of an object colliding with the ground and one another, using 1--256 convex parts per object on one GPU.
The inset reports the median time per step over 300 steps, averaged over 10 objects.
The increase in simulation cost motivates allocating a small part budget where it most improves contact accuracy.
\par
For a given budget, decomposition quality is commonly measured by the concavity of the \textit{worst part}~\cite{coacd,lcd}, because a single inaccurate part, such as one that fills the opening of a cup, can cause incorrect contacts and poor simulation quality.
A good decomposition should therefore allocate its parts to minimize this worst-part error~(\cref{fig:intro_story}).

Existing methods offer limited control over how this budget is distributed across the shape.
Classical methods such as V-HACD~\cite{vhacd} and CoACD~\cite{coacd} recursively split the shape until every part satisfies a concavity threshold.
Their part count is therefore determined by the threshold.
A specified budget requires \textit{tuning} the threshold for \textit{each} shape, or greedily merging parts afterward.
Learning Convex Decomposition~(LCD)~\cite{lcd} instead splits the shape recursively along a learned feature field until it reaches the requested part count.
These approaches are greedy: they commit to each cut as they proceed, without allocating the budget jointly across the shape.
They can therefore subdivide nearly convex regions while leaving concave regions within a single part.
For example, \ms{with 64 parts,} LCD~\cite{lcd} divides a straight bike handlebar into three parts~(\cref{fig:intro_story}).

\begin{figure}[t]
\centering
\makebox[\linewidth][c]{\includegraphics[width=1.05\linewidth, trim=14 9 11 11, clip]{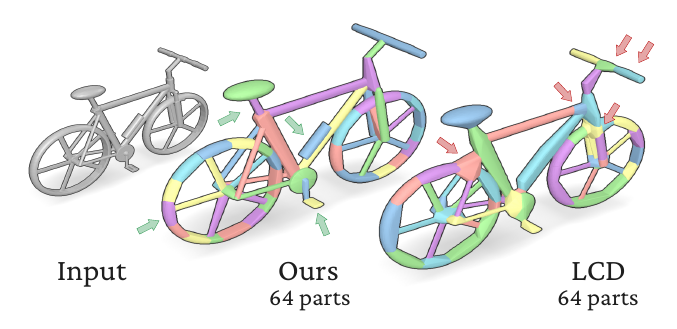}}
\caption{%
\textbf{\ms{LCD} spends its part budget in the wrong places} -- With the same budget of 64 parts, LCD~\cite{lcd} cuts simple straight pieces such as the handlebar into several parts and lumps detailed regions together~(red arrows); \methodname keeps straight pieces whole and instead spends its parts budget where the shape needs them~(green arrows).
}
\label{fig:\currfilebase}
\end{figure}

In contrast, \methodname first partitions the shape into small convex \textit{atoms}, then merges them \textit{bottom-up} into a hierarchy of candidate parts.
Because we select only after the hierarchy is built, we can allocate the budget jointly across the shape and draw on candidates at every resolution~(\cref{fig:multires}).
The atoms must be few enough to merge efficiently, yet fine enough to form accurate larger parts.

\methodname proceeds in three steps:~\begin{enumerate*}[label=(\roman*),itemjoin={;~},itemjoin*={; and~}] \item a visibility feature field guides a top-down partition of the shape into a moderate number of convex atoms, which keeps the merging tractable \item we repeatedly merge neighboring parts according to an estimate of the concavity of their union, and the merges form a hierarchy of candidate parts at multiple resolutions \item a dynamic program selects the decomposition within this hierarchy that minimizes the worst-part concavity under a given budget \end{enumerate*}.
\ms{Classic bottom-up methods~\cite{mamou2009simple,attene2008hierarchical} start from the triangles or tetrahedra of the mesh, often hundreds of thousands, and merge neighbors one pair at a time.
Scoring every such merge by an estimate of the merged part's error can take more than ten minutes per shape, and simplifying the mesh first raises the worst part~(\cref{fig:ablation_triangles}).
With a moderate number of atoms, we can afford this estimate for every candidate part, without simplifying the shape.}

To decompose shapes in a fraction of a second, we further train \methodnamenet, a network whose architecture we design for this task, on the decompositions of \methodname for over 86,000 shapes from HY3D-Bench~\cite{hy3dbench2026}~(\cref{fig:network}).
To the best of our knowledge, \methodnamenet is the first network that directly decomposes an input mesh into convex parts, and it comes close to state-of-the-art methods in its metrics while running \ms{up to two orders of magnitude faster}.

\begin{figure}[b]
\centering
\includegraphics[width=\linewidth, trim=103 0 97 23, clip]{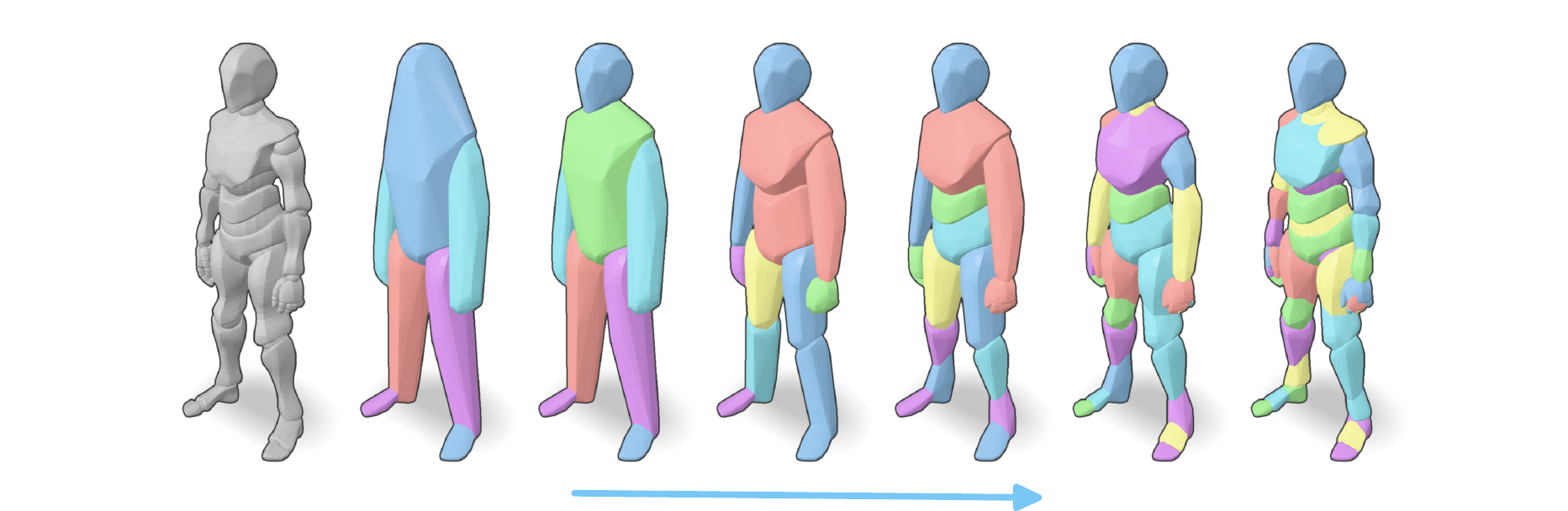}
\caption{%
\textbf{Multi-resolution decomposition} -- Input~(left) and the parts of \methodname at increasing budgets~(left to right), all selected from the same hierarchy.
}
\label{fig:\currfilebase}
\end{figure}

\begin{figure*}[t]
\centering
\includegraphics[width=\linewidth,trim=60bp 0bp 65bp 0bp,clip]{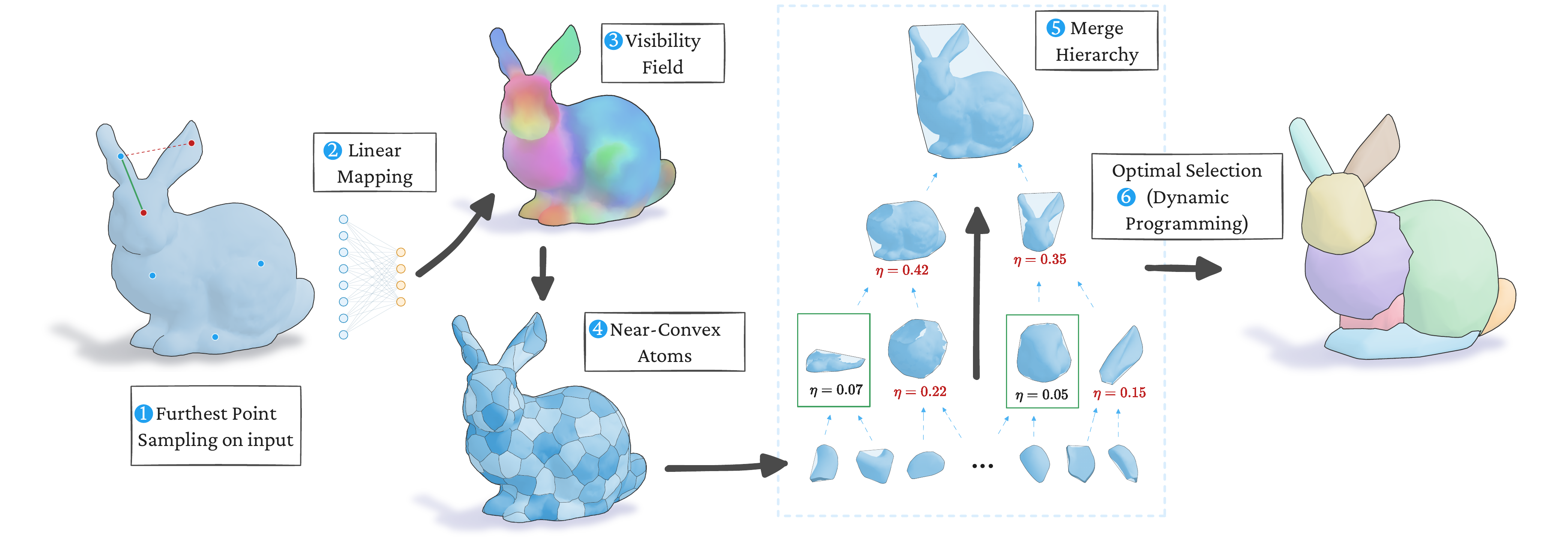}
\captionsetup{singlelinecheck=false}
\caption[Overview of \methodname]{%
\textbf{Method} -- We visually illustrate the \methodname algorithm.
\begin{enumerate*}[label={\stepnum{\arabic*}},itemjoin={;~}]
\item First, \ms{samples are placed inside the shape and landmarks are picked among them} by furthest point sampling
\item pairs that see each other inside the shape~(green) or not~(red) supervise a linear map
\item the map gives a visibility feature field
\item the field guides a top-down break-up into convex atoms
\item the atoms are merged bottom-up into one hierarchy whose nodes carry a convexity error measure $\partError$
\item an exact dynamic program selects, for each budget, the nodes whose largest $\partError$ is smallest \end{enumerate*}.
}
\label{fig:\currfilebase}
\end{figure*}

\section{Related work}
\label{sec:background}
The exact decomposition of a shape into the fewest convex pieces is NP-hard~\cite{orourke1983some, chazelle1984convex}.
In practice, methods require only that each part be \textit{nearly} convex~\cite{lien2006approximate, lien2007approximate} and represent each part with a convex proxy for collision detection and simulation.
CoACD~\cite{coacd} introduced the \textit{concavity score} to measure near-convexity, a metric that became common in recent works~\cite{lcd}.
This score is the larger of two terms, the Hausdorff distance from the part's surface to the surface of its convex hull, and a volume term that \ms{is zero for a convex part and grows with the extra volume the hull adds}.

{\em Top-down} methods, the most common type, split any part whose score exceeds a user threshold.
V-HACD~\cite{vhacd} voxelizes the shape and cuts the voxels with axis-aligned planes, while CoACD~\cite{coacd} cuts the mesh itself and chooses each cutting plane by tree search.
Other methods choose the cuts with a learned policy~\cite{luo2025rlacd}, apply several non-crossing cuts per step~\cite{ghosh2013fast}, protect the space that agents must navigate~\cite{andrews2024navigation}, or move the search to the GPU~\cite{fokin2026visacd,shi2026cuacd}.

{\em Bottom-up} methods instead start from small elements. HACD~\cite{mamou2009simple} clusters the faces of the mesh surface, and HCA~\cite{attene2008hierarchical} merges the tetrahedra of the solid into a hierarchy of convex pieces from which the parts are picked by a threshold.
\ms{Both trail current top-down methods~(\cref{tab:main}).}

\paragraph{Part counts and contact accuracy}
One inaccurate part is enough to break contact: in simulated robot insertion with millimeter clearances, \citet{bronars2026blind} find that CoACD and V-HACD leave material inside the hole at every setting, so that a peg stops on the rim.
Scene generation for robot simulation depends on the decomposition as well.
SceneSmith~\cite{pfaff2026scenesmith} decomposes every object with V-HACD under a fixed part budget per object type, and does not employ CoACD because it inflates the collision geometry, so that stacked objects appear to float, and because it takes one to two orders of magnitude longer to compute.
V-HACD and CoACD~\cite{vhacd,coacd} accommodate a requested part count by greedily merging the parts of a threshold-driven decomposition until that count is reached.
For animated meshes, \citet{thul2018approximate} take the part count as input.
\citet{knodt2026convex} reach a given number of colliders by greedily merging parametric primitives such as boxes, capsules and spheres, and Empart~\cite{vu2025empart} lets users set different tolerances in different regions of a mesh.
In contrast to these greedy and threshold-based choices, \methodname finds the parts by an exact selection over its hierarchy.

\paragraph{Learned decomposition}
Learning-based methods come to decomposition from shape abstraction, where a shape is approximated by a few simple primitives such as cuboids~\cite{tulsiani2017learning}, superquadrics~\cite{paschalidou2019superquadrics}, or convexes combined with Boolean operations~\cite{vavilala2024convex}.
CvxNet~\cite{deng2020cvxnet} and BSP-Net~\cite{chen2020bsp} reconstruct a shape as a union of convexes bounded by learned planes, but they struggle on shapes outside their training data~\cite{lcd}.
The LCD method of~\citet{lcd} learns a feature field whose clusters are nearly convex, with a self-supervised objective derived from the definition of convexity.
The field of \methodname is instead fitted to each shape \textit{without} relying on training data, and its clusters only define \textit{atoms}, with parts formed later by merging atoms.
Unlike CvxNet and BSP-Net, which regress the parameters of convexes, our network \methodnamenet groups points of the input surface and takes the hull of each group, and unlike LCD it \ms{outputs parts directly, without requiring clustering}.

\paragraph{Hierarchies and selection}
Geometry processing has long grouped mesh elements into simple pieces.
Progressive meshes~\cite{hoppe1996progressive} build a continuous level of detail by greedily collapsing edges, hierarchical face clustering~\cite{garland2001hierarchical} greedily merges faces into a hierarchy of nearly planar regions, and variational shape approximation~\cite{cohensteiner2004variational} finds such regions by clustering.
Outside convex decomposition, dynamic programming is a standard way to choose the best cut of a hierarchy: scale-sets~\cite{guigues2006scale} and hierarchical cuts~\cite{kiran2014global} select optimal partitions from segmentation hierarchies, and cost-complexity pruning~\cite{breiman1984classification} selects subtrees of decision trees.
We bring this idea to convex decomposition, with the ``worst part'' as the objective. %

\begin{figure}[t]
\centering
\includegraphics[width=\linewidth]{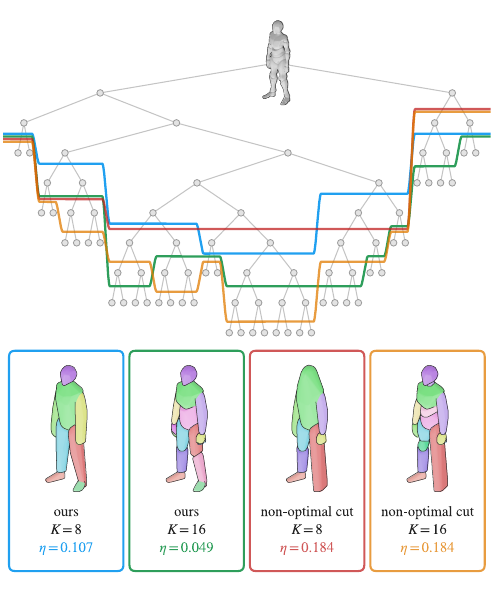}
\caption{%
{%
\textbf{One hierarchy, many cuts} -- Every cut of the hierarchy~(curves) is a convex decomposition framed in the curve's color~(bottom).
Our selection~(blue, green) picks the cut with the smallest worst-part concavity for $\partCount {=} \budgetEight$ and $\partCount {=} \budgetSixteen$ parts; non-optimal cuts with the same number of parts~(red, orange) leave much worse parts~(0.184 and 0.184 against 0.107 and 0.049).
}
}
\label{fig:tree_cuts}
\end{figure}

\section{Method}
\label{sec:method}
Given a mesh $\inputMesh$ with a well-defined inside and outside, \methodname builds a \textit{multi-resolution hierarchy} of convex parts~(\cref{fig:tree_cuts}).
The leaves are convex \ul{atoms}: small pieces whose hulls \ms{fit} the shape closely.
Each inner node is the union of its two children, and the root is the whole shape.
\ms{Our source code in the \SupplementaryMaterial{} answers finer implementation questions.}

\paragraph{Error of a node}
The error $\partError(\treeNode)$ of a node $\treeNode$ says how far its hull is from the true shape.
As in the concavity score of CoACD~\cite{coacd}, it is \ms{the larger of that score's two terms~(\cref{sec:background}), with the Hausdorff distance taken in both directions: how deep the shape's surface lies inside the hull, and how far the hull's surface lies from the shape's surface.}

\paragraph{Cut $\equiv$ decomposition}
A convex decomposition is a \textit{cut} through the hierarchy, a set of nodes that covers every atom exactly once~(\cref{fig:tree_cuts}).
Because one poor part is enough to cause false contacts, we select from the hierarchy the cut whose largest $\partError$ is smallest.
This is either the fewest parts whose largest $\partError$ is below a tolerance~($\defaultTolerance$ \ms{of the longest side of the shape's bounding box} by default) or a given number of parts.

\paragraph{Outline}
\Cref{fig:method} and \Cref{alg:overview} summarize how \methodname builds this hierarchy and selects from it.
This happens in three steps:
\begin{enumerate*}[label=(\roman*),itemjoin={~}]
\item a feature field that tells whether two points see each other inside the shape guides a top-down break-up of $\inputMesh$ into a moderate number of convex atoms;
\item the atoms are merged bottom-up, always joining the two touching parts whose union has the smallest error, until one part remains.
These merges form our hierarchy.
With only a moderate number of atoms, each merge can be judged by an estimate of the error of the union itself rather than by a \ms{cheaper stand-in measure}; %

\item an exact dynamic program finds the cut whose largest error is smallest for the chosen number of parts.
\end{enumerate*}

\subsection{Visibility field}
\label{sec:field}

Two points inside a shape are mutually visible if the line segment joining them lies entirely inside the shape.
Every pair of points in a convex part satisfies this condition, so points that cannot see each other must belong to different parts.
Following LCD~\cite{lcd}, we fit a feature field that brings mutually visible points close together \textit{in feature space} and pushes non-visible points apart.
This field guides the top-down partition into convex atoms.

\paragraph{A linear field fitted to each shape}
We sample points inside the shape and pick some of them as landmarks, spread within the shape by furthest point sampling.
Each sample is described by a binary vector with one entry per landmark, which says whether the sample sees that landmark.
A single linear layer maps this vector to a low-dimensional unit feature $\pointFeature$.
We fit it with a contrastive loss~\cite{lcd}: for a sample $\anchorPoint$, a sample $\positivePoint$ that $\anchorPoint$ sees, and a set $\negativeSet$ of samples that $\anchorPoint$ does not see, the loss pulls the feature of $\anchorPoint$ toward that of $\positivePoint$ and away from those of $\negativeSet$,
\begin{equation}
\fieldLoss = -\halfWeight \sum_{x \in \{\anchorPoint, \positivePoint\}} \log \frac{\expBase^{\featureSimilarity_{\anchorPoint\positivePoint}}}{\expBase^{\featureSimilarity_{\anchorPoint\positivePoint}} + \sum_{n \in \negativeSet} \expBase^{\featureSimilarity_{x n}}},
\label{eq:loss}
\end{equation}
where $\featureSimilarity_{xy}$ is the cosine similarity of $\pointFeature_x$ and $\pointFeature_y$.

\paragraph{\ms{Why fit the field per shape}}
A network trained once on a large dataset, as in LCD~\cite{lcd}, gives features only as good as the shapes it was trained on.
We instead fit the field to each shape from its own samples, so no new shape can fall outside a training distribution, and no training data is needed.
Because the map is linear, fitting per shape is fast and takes seconds.
Fitting also keeps the splits cheap: splitting based on the ``raw'' visibility vectors instead gives about the same worst part score, but makes the \ms{splitting} up to 30$\times$ slower~(\ms{\SupplementaryMaterial}).

\subsection{Atoms}
\label{sec:atoms}
Starting from the whole shape, we repeatedly bisect the part with the largest error by $k$-means (with $k {=} 2$) on the field features, until every part's error is below a small threshold.
If a part consists of pieces that do not touch, these pieces become separate parts before any bisection.
Because the field separates points that do not see each other, each bisection tends to cut where the shape \ms{is concave}. %

\subsection{Building the hierarchy by merging}
\label{sec:merge}
Every pair of touching atoms is a candidate, and we repeatedly merge the pair whose union has the smallest estimated error into a new node, until only one part remains.
To keep each estimate cheap, we compute once per shape a set of points on its surface and a grid of points outside it, each with its distance to the surface.
The surface points inside a candidate hull tell how deep the shape's surface lies inside it.
The outside points inside the hull tell how far the hull reaches away from the shape, by the largest of their distances, and how much empty volume it adds, by their number.
Each estimate thus reduces mostly to testing which points lie inside the hull, which we run in parallel on the GPU \ms{(details in our source code)}.
The merges form a binary hierarchy with $\hierarchySize$ nodes for $\atomCount$ atoms, whose every node is a candidate part.

\begingroup
\floatstyle{plain}
\restylefloat{algorithm}
\begin{algorithm}[!t]
\hrule
\smallskip
\begin{algorithmic}[1]
\Require mesh $\inputMesh$; tolerance $\partTolerance$, or a part count $\partCount$
\Ensure hierarchy $\mergeTree$ with $\partError$ error per node; parts $\partSet$
\State $\visibilityField \gets \visibilityMap(\inputMesh)$ \Comment{\ms{1. atoms}}
\State $\atomSet \gets \{\inputMesh\}$
\While{some $\atomA \in \atomSet$ has $\partError(\atomA) > \atomTolerance$}
    \State split the $\atomA$ of largest $\partError(\atomA)$ by $k$-means ($k = 2$) on $\visibilityField$
\EndWhile
\State $\mergeTree \gets \atomSet$ \Comment{\ms{2. hierarchy}}
\While{more than one part remains}
    \State pick the touching parts $\atomA, \atomB$ with least $\partError(\atomA \cup \atomB)$
    \State $\mergeTree \gets \mergeTree \cup \{\atomA \cup \atomB\}$
\EndWhile
\For{$\treeNode \in \mergeTree$, bottom-up} \Comment{\ms{3. selection}}
    \State $\budgetCost(\treeNode, \numOne) \gets \partError(\treeNode)$
    \State $\budgetCost(\treeNode, k) \gets \min_{i + j = k,\, \ms{i, j \ge 1}} \max\big(\budgetCost(\leftChild_{\treeNode}, i), \budgetCost(\rightChild_{\treeNode}, j)\big)$
\EndFor
\State $\partCount \gets \min\{k : \budgetCost(\treeRoot, k) \le \partTolerance\}$, unless $\partCount$ is given
\State $\partSet \gets$ the cut of $\mergeTree$ attaining $\budgetCost(\treeRoot, \partCount)$
\State \Return $\mergeTree, \partSet$
\end{algorithmic}
\hrule
\caption{%
\textbf{\methodname} -- A visibility field guides the partition into convex atoms, which are merged bottom-up into a hierarchy of candidate parts.
Dynamic programming selects the decomposition with the lowest worst-part concavity for a given part budget, or the fewest parts that satisfy a given tolerance.
}
\label{alg:overview}
\end{algorithm}
\endgroup

\subsection{Selection by dynamic programming}
\label{sec:select}
For a node $\treeNode$ and a part count $k$, let $\budgetCost(\treeNode, k)$ be the smallest worst error with which $k$ parts from the subtree of $\treeNode$ can cover $\treeNode$.
With one part, the only choice is $\treeNode$ itself, so $\budgetCost(\treeNode, \numOne) {=} \partError(\treeNode)$.
With $k {\ge} \numTwo$ parts, $\treeNode$ cannot be a part, so its two children $\leftChild_{\treeNode}$ and $\rightChild_{\treeNode}$ share them, with $i$ parts covering $\leftChild_{\treeNode}$ and $j = k - i$ covering $\rightChild_{\treeNode}$.
The worst part is then the worse of the two sides, and the best split is kept:
\begin{equation}
\budgetCost(\treeNode, k) = \min_{i + j = k,\; \ms{i, j \ge 1}} \max\big(\budgetCost(\leftChild_{\treeNode}, i), \budgetCost(\rightChild_{\treeNode}, j)\big).
\label{eq:select}
\end{equation}

\begin{figure}[t]
\centering
\begin{minipage}{\linewidth}
\setlength{\unitlength}{\linewidth}
\begin{picture}(1,0.025)
\fontsize{6.5}{7.5}\selectfont
\put(0.054913,0){\makebox(0,0)[b]{\strut Input}}
\put(0.162000,0){\makebox(0,0)[b]{\strut \textbf{\methodname}}}
\put(0.277457,0){\makebox(0,0)[b]{\strut \textbf{\methodnamenet}}}
\put(0.388728,0){\makebox(0,0)[b]{\strut LCD}}
\put(0.500000,0){\makebox(0,0)[b]{\strut CoACD}}
\put(0.611272,0){\makebox(0,0)[b]{\strut V-HACD}}
\put(0.722543,0){\makebox(0,0)[b]{\strut VisACD}}
\put(0.833815,0){\makebox(0,0)[b]{\strut HACD}}
\put(0.945087,0){\makebox(0,0)[b]{\strut HCA}}
\end{picture}\\[4pt]
\includegraphics[width=\linewidth]{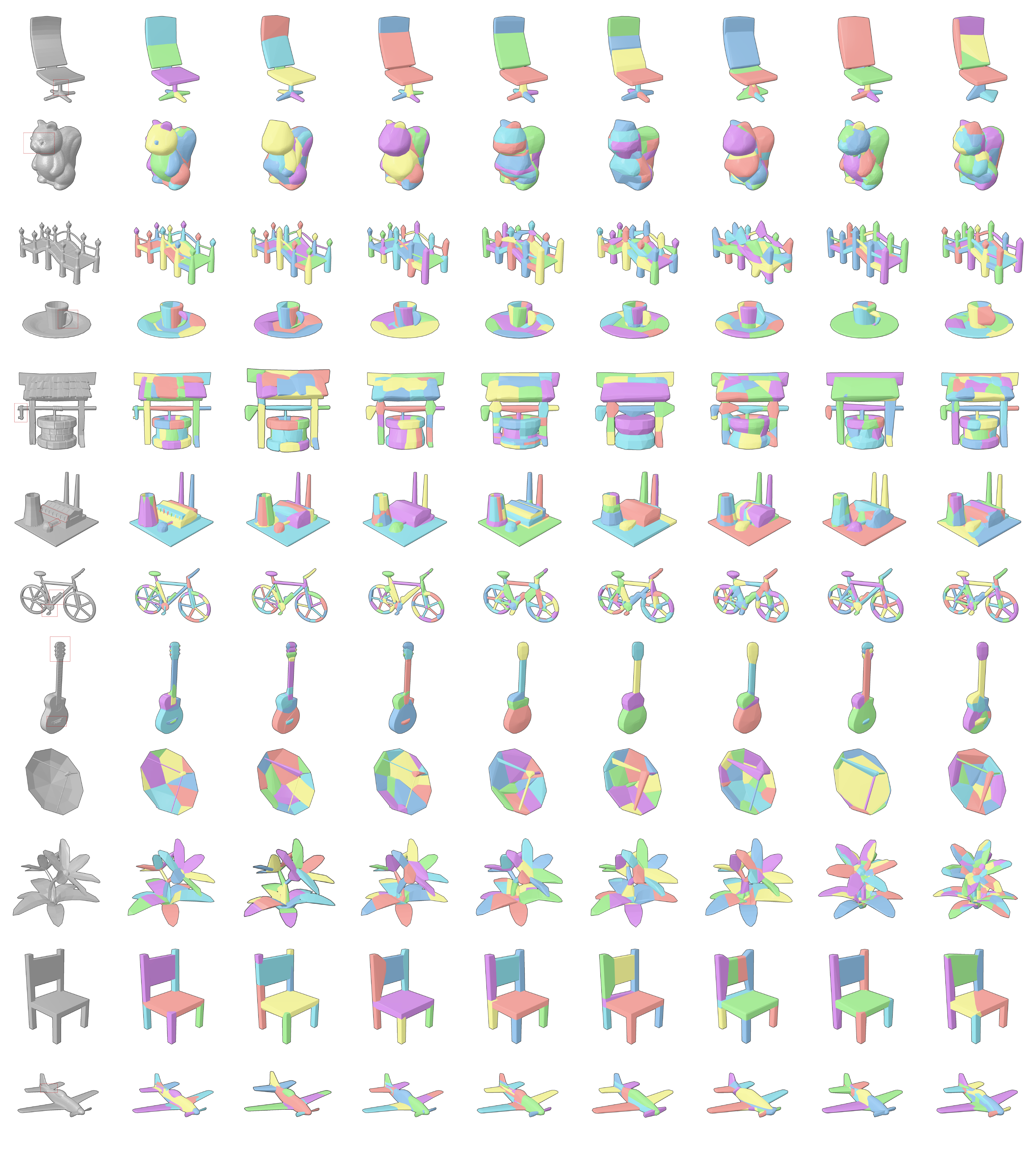}
\end{minipage}
\caption{%
\textbf{Qualitative comparison} -- Every method gets the same part budget; red boxes mark regions where the methods differ most.
Zoom in to inspect fine details in this high-resolution figure.
The \SupplementaryMaterial{} website provides an interactive 3D viewer of the qualitative results.
}
\label{fig:\currfilebase}
\end{figure}

\begin{figure*}[t]
\centering
\includegraphics[width=\textwidth]{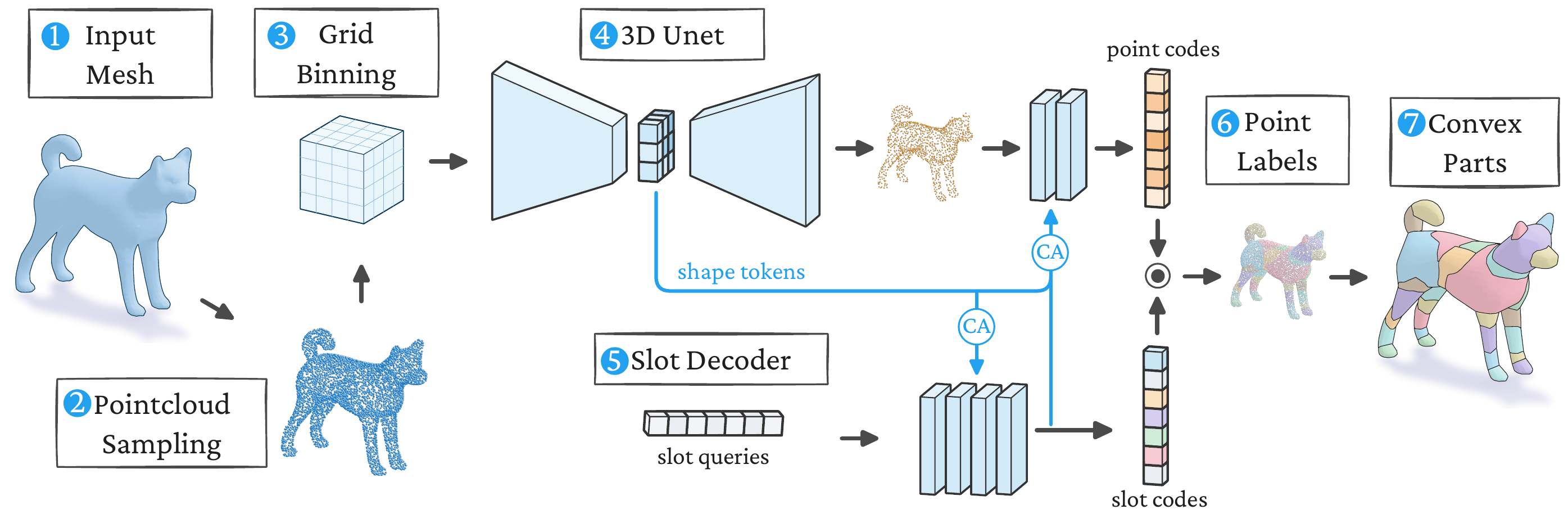}
\caption{%
\textbf{\methodnamenet} -- An amortized version of \methodname.
\stepnum{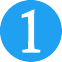}~The input mesh is \stepnum{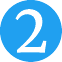}~sampled as a point cloud, \stepnum{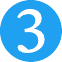}~binned into a grid, and \stepnum{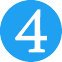}~encoded by a 3D U-Net into point codes and shape tokens.
\stepnum{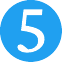}~A slot decoder turns learned slot queries into slot codes by attending to the shape tokens, \stepnum{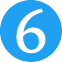}~each point takes the slot whose code best matches its own, and \stepnum{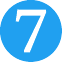}~the convex hull of each slot's points is one part.
}
\label{fig:\currfilebase}
\end{figure*}

We compute $\budgetCost$ bottom-up, so that $\budgetCost(\treeRoot, \partCount)$ is the smallest worst error the hierarchy allows for the whole shape with $\partCount$ parts, and tracing the best splits back down gives the parts.
Without a given $\partCount$, we take the fewest parts with~$\budgetCost(\treeRoot, k) \le \partTolerance$.

\subsection{\methodnamenet{}\ms{:} learning from \methodname}
\label{sec:chopnet}

Applications that decompose hundreds or thousands of objects, such as the generation of simulation-ready scenes~\cite{pfaff2026scenesmith}, benefit from computationally efficient decomposition.
Because \methodname needs no training data, it can label a large collection of shapes for a network that learns to decompose directly.
We thus train~\methodnamenet~(\cref{fig:network}) on the decompositions of \methodname for over 86,000 shapes from HY3D-Bench~\cite{hy3dbench2026}, together with about 7,300 procedurally generated shapes whose convex pieces are known by construction.

\paragraph{Architecture}
Its input is a set of points sampled on the surface of the mesh, and its output assigns each point to a part.
A 3D U-Net encodes the points into a code per point and a set of tokens that summarize the shape.
A decoder turns a fixed set of learned slot queries into slot codes by attending to these tokens, and each point takes the slot whose code best matches its own.
Each part is then the convex hull of the points of one slot.

\paragraph{Training}
Because the slots come out in no particular order, we first pair each labeled part with one slot, choosing the pairing in which the slots' point masks best agree with the parts (i.e.~via Hungarian matching as in~\citet{cheng2022masked}).
We then train with a cross-entropy that makes each point choose the slot of its part, a binary cross-entropy that marks the paired slots as used and the others as unused, and a binary cross-entropy plus a Dice loss that make each paired slot cover exactly the points of its part.
\ms{The last two follow~\citet{cheng2022masked}.}

\paragraph{Variable part count}
The network chooses its own number of parts, and to reach a requested number, we repeatedly merge the two touching parts whose union adds the least empty space per unit area of its hull.
This merge adds little to the runtime because it never builds a convex hull.
Each part is summarized by how far it reaches in a fixed set of directions, the reach of a union is the larger of the two in each direction, and the empty space a merge would add is estimated from random points tested against these reaches, all on the GPU.
Note that the runtimes of \methodnamenet in \Cref{tab:runtime} include this merge.

\section{Experiments}
\label{sec:experiments}

\Cref{fig:teaser} shows that \methodname has the lowest worst-part concavity on both benchmarks at every tested part count.
Its reconstruction error is comparable or lower~(\cref{fig:pareto_recon}), and each of its three steps contributes to this result~(\cref{fig:ablation}).
\Cref{fig:teaser} and \Cref{tab:runtime} further show that \methodnamenet decomposes a shape in a fraction of a second, with worst-part concavity close to that of the best existing methods.

\begin{table*}[t]
\centering
\footnotesize
\setlength{\tabcolsep}{9pt}
\newcommand{\mline}[1]{\textcolor[HTML]{#1}{\rule[0.5ex]{0.9em}{1.2pt}}\hspace{0.3em}}
\newcommand{\medal}[1]{\textcolor[HTML]{#1}{\scalebox{1.35}{$\bullet$}}}
\newcommand{\nomedal}{\phantom{\scalebox{1.35}{$\bullet$}}}
\newlength{\gainmarkwidth}
\settowidth{\gainmarkwidth}{\nomedal}
\newcommand{\gaincell}[1]{\hspace{0.5em}#1\,\makebox[\gainmarkwidth][c]{\%}}
\protected\def\sepmark{}
\def\setsepmark#1#2{\protected\gdef\sepmark{\tikz[remember picture,overlay]\coordinate (#1) at (0,#2);\gdef\sepmark{}}}
\resizebox{\linewidth}{!}{%
\begin{tabular}{l rrrr@{\hspace{\tabcolsep}\sepmark\hspace{\tabcolsep}}rrrr}
& \multicolumn{4}{c}{V-HACD set} & \multicolumn{4}{c}{PartObjaverse-Tiny} \\
\cmidrule(lr){2-5}\cmidrule(lr){6-9}
\setsepmark{splittop}{2.3ex}Parts & \multicolumn{1}{c}{8} & \multicolumn{1}{c}{16} & \multicolumn{1}{c}{32} & \multicolumn{1}{c}{64} & \multicolumn{1}{c}{8} & \multicolumn{1}{c}{16} & \multicolumn{1}{c}{32} & \multicolumn{1}{c}{64} \\
\midrule
\multicolumn{9}{l}{\textit{Worst-part concavity $\lowerIsBetter$}} \\
\mline{74B3E4}LCD~\cite{lcd} & 20.30\,\nomedal & 13.71\,\nomedal & 8.27\,\medal{A8A9AD} & 5.19\,\medal{A8A9AD} & 30.07\,\nomedal & 20.03\,\nomedal & 13.23\,\medal{A8A9AD} & 10.08\,\medal{A8A9AD} \\
\mline{222222}CoACD~\cite{coacd} & 18.64\,\medal{B87333} & 12.62\,\medal{B87333} & 9.97\,\nomedal & 9.76\,\nomedal & 24.57\,\nomedal & 17.35\,\medal{A8A9AD} & 14.69\,\nomedal & 13.20\,\nomedal \\
\mline{8C8C8C}V-HACD~\cite{vhacd} & 20.04\,\nomedal & 15.03\,\nomedal & 10.96\,\nomedal & 9.09\,\nomedal & 22.59\,\medal{A8A9AD} & 17.74\,\medal{B87333} & 14.44\,\medal{B87333} & 11.44\,\medal{B87333} \\
\mline{D81B87}VisACD~\cite{fokin2026visacd} & 17.74\,\medal{A8A9AD} & 12.43\,\medal{A8A9AD} & 10.24\,\nomedal & 10.12\,\nomedal & 22.85\,\medal{B87333} & 19.37\,\nomedal & 16.67\,\nomedal & 14.93\,\nomedal \\
\mline{E08A1E}HACD$^\ddagger$~\cite{mamou2009simple} & \ms{23.13}\,\nomedal & \ms{18.05}\,\nomedal & \ms{16.02}\,\nomedal & \ms{15.55}\,\nomedal & 29.56\,\nomedal & 23.21\,\nomedal & 22.07\,\nomedal & 19.95\,\nomedal \\
\mline{7B4FA0}HCA$^\ddagger$~\cite{attene2008hierarchical} & 24.75\,\nomedal & 19.44\,\nomedal & 14.44\,\nomedal & 10.22\,\nomedal & 28.24\,\nomedal & 23.54\,\nomedal & 20.42\,\nomedal & 19.36\,\nomedal \\
\midrule
\mline{2E9E5B}\textbf{\methodnamenet~(ours)} & 21.15\,\nomedal & 13.60\,\nomedal & 8.81\,\medal{B87333} & 6.42\,\medal{B87333} & 24.59\,\nomedal & 19.58\,\nomedal & 15.22\,\nomedal & 12.27\,\nomedal \\
\mline{A51C1C}\textbf{\methodname~(ours)} & \textbf{15.63}\,\medal{D4AF37} & \textbf{9.11}\,\medal{D4AF37} & \textbf{5.72}\,\medal{D4AF37} & \textbf{3.72}\,\medal{D4AF37} & \textbf{18.00}\,\medal{D4AF37} & \textbf{11.74}\,\medal{D4AF37} & \textbf{7.85}\,\medal{D4AF37} & \textbf{5.49}\,\medal{D4AF37} \\
\hspace{1.2em}Relative gain & \gaincell{+11.9} & \gaincell{+26.7} & \gaincell{+30.8} & \gaincell{+28.3} & \gaincell{+20.3} & \gaincell{+32.3} & \gaincell{+40.7} & \gaincell{+45.5} \\
\midrule
\midrule
\multicolumn{9}{l}{\textit{Chamfer$\lowerIsBetter$ (reconstruction)}} \\
\mline{74B3E4}LCD~\cite{lcd} & 2.88\,\medal{B87333} & 2.16\,\nomedal & 1.72\,\nomedal & 1.64\,\nomedal & 4.81\,\nomedal & 3.05\,\nomedal & 2.09\,\medal{B87333} & 1.67\,\medal{B87333} \\
\mline{222222}CoACD~\cite{coacd} & 4.08\,\nomedal & 3.26\,\nomedal & 2.96\,\nomedal & 2.98\,\nomedal & 4.94\,\nomedal & 3.71\,\nomedal & 3.13\,\nomedal & 2.84\,\nomedal \\
\mline{8C8C8C}V-HACD~\cite{vhacd} & \textbf{2.81}\,\medal{D4AF37} & 2.13\,\medal{B87333} & 1.80\,\nomedal & 1.65\,\nomedal & \textbf{3.38}\,\medal{D4AF37} & 2.64\,\medal{A8A9AD} & 2.21\,\nomedal & 1.99\,\nomedal \\
\mline{D81B87}VisACD~\cite{fokin2026visacd} & 4.02\,\nomedal & 3.19\,\nomedal & 2.71\,\nomedal & 2.49\,\nomedal & 4.79\,\nomedal & 3.96\,\nomedal & 3.47\,\nomedal & 3.22\,\nomedal \\
\mline{E08A1E}HACD$^\ddagger$~\cite{mamou2009simple} & \ms{3.38}\,\nomedal & \ms{2.66}\,\nomedal & \ms{2.29}\,\nomedal & \ms{2.07}\,\nomedal & 5.74\,\nomedal & 4.28\,\nomedal & 3.37\,\nomedal & 2.79\,\nomedal \\
\mline{7B4FA0}HCA$^\ddagger$~\cite{attene2008hierarchical} & 3.16\,\nomedal & 2.28\,\nomedal & 1.63\,\medal{B87333} & \textbf{1.22}\,\medal{D4AF37} & 5.61\,\nomedal & 4.27\,\nomedal & 3.43\,\nomedal & 2.82\,\nomedal \\
\midrule
\mline{2E9E5B}\textbf{\methodnamenet~(ours)} & 3.06\,\nomedal & 2.10\,\medal{A8A9AD} & 1.59\,\medal{A8A9AD} & 1.33\,\medal{A8A9AD} & 3.79\,\medal{B87333} & 2.73\,\medal{B87333} & 1.97\,\medal{A8A9AD} & 1.49\,\medal{A8A9AD} \\
\mline{A51C1C}\textbf{\methodname~(ours)} & 2.83\,\medal{A8A9AD} & \textbf{1.98}\,\medal{D4AF37} & \textbf{1.54}\,\medal{D4AF37} & 1.43\,\medal{B87333} & 3.47\,\medal{A8A9AD} & \textbf{2.31}\,\medal{D4AF37} & \textbf{1.63}\,\medal{D4AF37} & \textbf{1.33}\,\medal{D4AF37} \\
\setsepmark{splitbot}{-1.0ex}\hspace{1.2em}Relative gain & \gaincell{$-$0.7} & \gaincell{+7.0} & \gaincell{+5.5} & \gaincell{$-$17.2} & \gaincell{$-$2.7} & \gaincell{+12.5} & \gaincell{+22.0} & \gaincell{+20.4}
\end{tabular}%
\definecolor{splitblue}{HTML}{20A0F0}\begin{tikzpicture}[remember picture,overlay]\draw[splitblue, line width=0.8pt, dash pattern=on 0.8pt off 1.6pt] (splittop) -- (splitbot);\end{tikzpicture}%
}
\caption{%
\textbf{Quantitative comparison at fixed part budgets.} Mean over shapes of the worst-part concavity and of the reconstruction error~(Chamfer distance to the input), both $\times \metricScale$, lower is better, with every method asked for the same number of parts on every shape.
V-HACD is V-HACD~4.
$^\ddagger$Our implementations from the papers.
They never merge separate pieces, so on PartObjaverse-Tiny they run on a watertight copy of the input, as in \Cref{fig:teaser,fig:pareto_recon}.
Gold, silver, and bronze dots mark the best three per column, best in bold.
Relative gain is ours against the best other method in that column, positive when ours is lower.
}
\label{tab:\currfilebase}
\end{table*}

\newsavebox{\experimentPlotsBox}
\sbox{\experimentPlotsBox}{%
\begin{minipage}{\columnwidth}
\captionsetup{hypcap=false,skip=7pt}
\begin{minipage}{\linewidth}
\centering
\includegraphics[width=\linewidth]{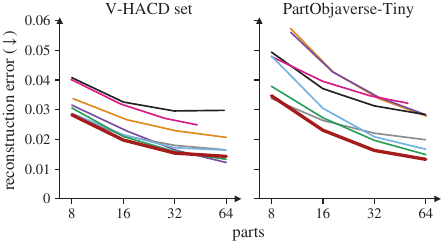}
\captionof{figure}{%
\textbf{Reconstruction error against \#parts} -- Mean Chamfer distance between the parts and the input~(lower is better) on the V-HACD set and PartObjaverse-Tiny, with every method given the same number of parts on every shape.
Curves show \textcolor[HTML]{A51C1C}{\textbf{\methodname}}, \textcolor[HTML]{74B3E4}{\textbf{LCD}~\cite{lcd}}, \textcolor[HTML]{222222}{\textbf{CoACD}~\cite{coacd}}, \textcolor[HTML]{8C8C8C}{\textbf{V-HACD}~\cite{vhacd}}, \textcolor[HTML]{D81B87}{\textbf{VisACD}~\cite{fokin2026visacd}}, \textcolor[HTML]{E08A1E}{\textbf{HACD}~\cite{mamou2009simple}}, \textcolor[HTML]{7B4FA0}{\textbf{HCA}~\cite{attene2008hierarchical}}, and \textcolor[HTML]{2E9E5B}{\textbf{\mbox{\methodnamenet}}}.
On PartObjaverse-Tiny, HACD and HCA run on a watertight copy of the input, as in \Cref{fig:teaser}, \ms{and keep its separate shells apart, so their lines sit at the number of parts they deliver}.
VisACD can only merge its parts down to the requested number, so its line sits at the number of parts it delivers.
}
\label{fig:\currfilebase}
\end{minipage}
\par\smallskip
\begin{minipage}{\linewidth}
\centering
\includegraphics[width=\linewidth]{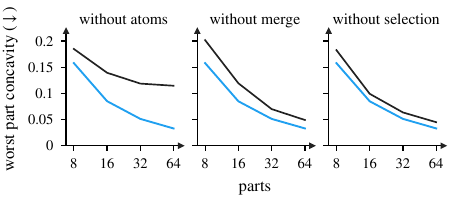}
\captionof{figure}{%
\textbf{Ablations, one stage removed at a time} -- Mean worst-part concavity over 20 diverse, stratified examples selected for visualization and ablations~(lower is better).
{We compare \textcolor[HTML]{20A0F0}{\textbf{\methodname}} with each \textcolor[HTML]{222222}{\textbf{ablation}}.}
Without atoms, we start from triangles and apply our merge and selection~(left).
Without merging, we build a top-down hierarchy and apply our selection~(middle).
Without selection, we stop merging our atoms at the requested number of parts~(right).
}
\label{fig:\currfilebase}
\end{minipage}
\par\smallskip
\begin{minipage}{\linewidth}
\centering
\includegraphics[width=\linewidth]{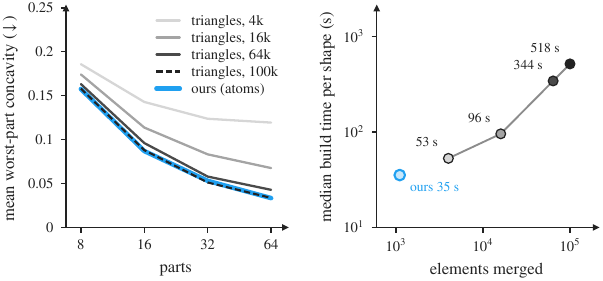}
\captionof{figure}{%
\textbf{Atoms against triangles} -- Mean worst-part concavity~(lower is better) when our merge and selection start from convex atoms or from the triangles of the mesh simplified to 4k, 16k, 64k, or 100k faces, the last being every face of the working mesh~(left).
Median time per shape to build the hierarchy against the number of elements merged~(right).
}
\label{fig:\currfilebase}
\end{minipage}

\end{minipage}%
}
\newcommand{\placeExperimentPlots}{%
\begin{figure}[!tp]
\centering
\usebox{\experimentPlotsBox}
\end{figure}%
}

\subsection{Setup}

We evaluate on two benchmarks used by LCD~\cite{lcd}.
The V-HACD set holds the 61 test shapes of V-HACD~\cite{vhacd}, mostly single closed meshes such as animals, figures, and mechanical parts.
PartObjaverse-Tiny~\cite{yang2024sampart3d} holds Objaverse objects of many categories, and we use the 176 objects of the evaluation subset of LCD~\cite{lcd}.
These objects consist of many separate pieces, and most methods have a larger worst part on them than on the V-HACD set.
Every method receives the same input mesh for each shape.

We compare with LCD~\cite{lcd}, using its released model, with CoACD~\cite{coacd} and V-HACD~\cite{vhacd} (version 4), and with VisACD~\cite{fokin2026visacd}.
We also report our network \methodnamenet~(\cref{sec:chopnet}), which reaches the requested number of parts with its greedy merge.
We ask every method for the same number of parts on every shape~(8, 16, 32, and 64).
LCD~takes this number as input, and V-HACD takes it as a maximum number of hulls.
For~CoACD, we search its concavity threshold on each shape until it returns the requested number, and fall back to its own merging when no threshold does.
VisACD~reaches the requested number by merging its own decomposition, which may have fewer parts, so we report it at the count it returns.
We average over the shapes for which every method returns a result.
To measure the worst part, we use the evaluation code of LCD~\cite{lcd}, which computes the concavity score of CoACD~\cite{coacd} for every part and keeps the largest~(\cref{sec:background}).
To measure how well the parts reproduce the shape, we compute the Chamfer distance between the union of the parts and the input.

\subsection{Comparison with existing methods}

\methodname has the lowest worst-part concavity at every number of parts on both benchmarks~(\cref{tab:main,fig:teaser}).
LCD, the strongest baseline, splits the shape top-down and commits to each cut, so it cannot move parts out of a region it has already split.
Our worst part also rises when a top-down tree on our own field replaces our merge~(\cref{fig:ablation}), so the order of the decisions is one reason for the gap.
CoACD improves little beyond 32 parts, so its gap to \methodname on the V-HACD set grows from 16\% at 8 parts to 62\% at 64 parts.
\methodname also needs far fewer parts for the same worst part.
On the V-HACD set, it matches the worst part of LCD at 64 parts with a median of 38 parts, and that of CoACD and V-HACD with 15.
The lower worst part does not come at the cost of fidelity~(\cref{tab:main,fig:pareto_recon}), and \Cref{fig:results_main} compares the parts of all methods.
\methodnamenet comes close to these methods while running \ms{up to two orders of magnitude faster}~(\cref{tab:runtime}).

\subsection{Comparison with bottom-up methods}

\methodname also outperforms the classic bottom-up methods HACD~\cite{mamou2009simple} and HCA~\cite{attene2008hierarchical}~(\cref{tab:main}).
They merge from the triangles or tetrahedra of the mesh, hundreds of thousands per shape, where \ms{scoring every merge by the error of the merged part} is out of reach, so they merge by \ms{cheaper stand-in measures}: HCA by the volume a hull adds, which favors merges across thin gaps, and HACD by a mix of concavity and the shape of the patch.
Our convex atoms, at most a few thousand, keep \ms{this error-based merge} and the selection affordable without simplifying the shape.
We implemented both methods from their papers; details are in the \SupplementaryMaterial.

\subsection{Ablations}
\label{sec:ablations}

\placeExperimentPlots

Each of the three steps contributes, since removing any one of them raises the worst part metric %
(\cref{fig:ablation}).
We run the ablations on 20 diverse, stratified examples selected for visualization and ablations.
Without the atoms, we start the merge from triangles, as HACD does, on a mesh simplified to 4,000 faces, which hides fine geometry from the error estimate.
Starting from triangles matches the atoms only when every face of the working mesh is kept~(\cref{fig:ablation_triangles}), but then the merge handles about 90 times more elements and the build takes about 15 times longer.
Without the merge, the hierarchy is the top-down tree of $k$-means splits~($k = 2$) on the visibility field, which commits to its early cuts.
Without the selection, we stop the merge at the requested number of parts and keep the parts that the merge order happened to produce.
We analyze the remaining design choices, the field sizes, the feature dimension, and fitting the field against using the raw visibility vectors, in \SupplementaryMaterial.

\section{Conclusions}
\label{sec:conclusion}

We presented \methodname, a convex decomposition method for applications that fix the number of parts.
Its atoms, merged bottom-up, give a hierarchy of candidate convex parts, and an exact selection over this hierarchy keeps the worst part as small as the budget allows.
Because the atoms are few, every candidate can be \ms{scored} by an estimate of its own error, and the selection can spend the budget on the regions that are hardest to approximate.
On both benchmarks, it leaves a smaller worst part than every compared method at every tested count, with comparable or lower reconstruction error.
Because \methodname needs no training data, it can label large collections of shapes, and on its decompositions we trained \methodnamenet, the first network that directly decomposes a mesh into convex parts \ms{in a fraction of a second}.
The same hierarchy could also share one budget across the objects of a scene or the links of an articulated object, which we leave to future work.

\paragraph{Limitations}
\methodname spends most of its time building the hierarchy and selecting from it~(\cref{tab:runtime}).
This is fast enough to prepare simulation assets offline, but too slow to decompose shapes on the fly, and parallelizing the merge would shorten it.
Although we introduced \methodnamenet, work on direct decomposition is still early, and \methodnamenet needs a fast greedy merge to reach the requested number of parts.
A natural next step is to build this control into the network itself.
\methodname also needs a mesh with a well-defined inside, since both the visibility field and the part error test whether points lie inside the shape.
Inputs without one first go through a watertight copy, which can slightly thicken thin walls and lose features thinner than its voxels.

\begin{table}[!t]
\centering
\footnotesize
\setlength{\tabcolsep}{3.5pt}
\newcommand{\rline}[1]{\textcolor[HTML]{#1}{\rule[0.5ex]{0.9em}{1.2pt}}\hspace{0.3em}}
\providecommand{\medal}[1]{\textcolor[HTML]{#1}{\scalebox{1.35}{$\bullet$}}}
\providecommand{\nomedal}{\phantom{\scalebox{1.35}{$\bullet$}}}
\begin{tabular}{lrr}
Method & \multicolumn{1}{c}{V-HACD set} & \multicolumn{1}{c}{PartObjaverse-Tiny} \\
\midrule
\rline{7B4FA0}HCA~\cite{attene2008hierarchical} & 147.71\,\nomedal & 162.65\,\nomedal \\
\rline{74B3E4}LCD~\cite{lcd} & 24.56\,\nomedal & 37.22\,\nomedal \\
\rline{222222}CoACD~\cite{coacd} & 21.27\,\nomedal & 31.89\,\nomedal \\
\rline{D81B87}VisACD~\cite{fokin2026visacd} & 11.49\,\nomedal & 20.21\,\nomedal \\
\rline{E08A1E}HACD~\cite{mamou2009simple} & 3.82\,\nomedal & 3.95\,\nomedal \\
\rline{8C8C8C}V-HACD~\cite{vhacd} & 1.72\,\medal{B87333} & 1.84\,\medal{B87333} \\
\rline{F2C500}CuACD$^\dagger$~\cite{shi2026cuacd} & 0.44\,\medal{A8A9AD} & 0.51\,\medal{A8A9AD} \\
\midrule
\rline{A51C1C}\textbf{\methodname~(ours)} & 45.77\,\nomedal & 86.61\,\nomedal \\ %
\rline{2E9E5B}\textbf{\methodnamenet~(ours)} & \textbf{0.29}\,\medal{D4AF37} & \textbf{0.34}\,\medal{D4AF37} \\
\end{tabular}
\caption{%
\textbf{Runtime.} Seconds per shape for 32 parts~(five shapes per benchmark, RTX 5070 Ti); one \methodname run gives every number of parts.
$^\dagger$Time reported by its authors~(RTX 4090) plus our decimation of the input to 10\% of its faces, which it requires.
}
\label{tab:\currfilebase}
\end{table}

\section*{LLM Usage Statement}
We used two LLM-based assistants, Claude (Anthropic) and Codex (OpenAI), in three ways.
First, as coding assistants, to help implement the algorithms and write the evaluation and visualization scripts.
Second, to help search for related work.
Third, to help draft and edit the text.
The authors designed the method and the experiments, checked all code, results and citations, and take full responsibility for the content of the paper.

\clearpage
{
    \small
    \bibliographystyle{ieeenat_fullname}
    \bibliography{main}
}

\clearpage
\setcounter{section}{0}\setcounter{figure}{0}\setcounter{table}{0}
\renewcommand{\thefigure}{S\arabic{figure}}
\renewcommand{\thetable}{S\arabic{table}}
\renewcommand{\thesection}{S\arabic{section}}
\maketitlesupplementary
\section{Design choices of the visibility field}
\label{sec:supp_design}
We vary each design choice of the field, 4,096 samples, 512 landmarks and a 32-dimensional feature~(Sec.~3.1), on the 20 ablation shapes of Sec.~4.4, with everything else fixed.
These choices mainly set how many atoms \methodname needs and how long it takes to reach them.

\begin{figure}[t]
\centering
\includegraphics[width=0.85\linewidth]{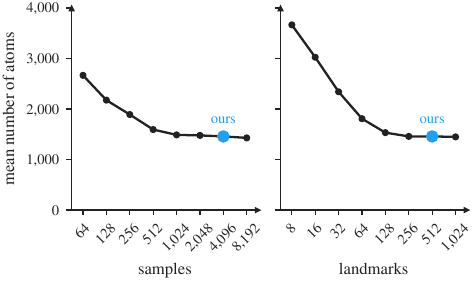}
\caption{%
\textbf{Field sizes.} Mean number of atoms on the 20 ablation shapes against the number of samples~(left) and of landmarks~(right).
}
\label{fig:supp_field_sizes}
\end{figure}

\paragraph{Field sizes}
A small field~(\cref{fig:supp_field_sizes}) describes visibility coarsely, so the splitting needs more atoms, on average 2,667 with 64 samples and 3,666 with 8 landmarks, against 1,442 with ours.
Larger fields keep the atom count about level.

\begin{figure}[t]
\centering
\includegraphics[width=0.85\linewidth]{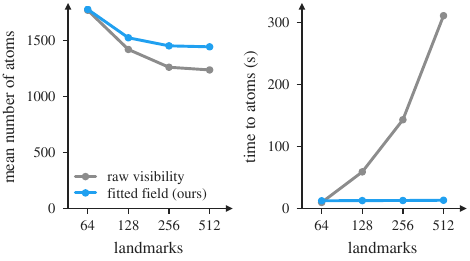}
\caption{%
\textbf{Fitted field against raw visibility vectors.} Mean number of atoms~(left) and time to reach them~(right, five shapes) against the number of landmarks.
}
\label{fig:supp_raw}
\end{figure}

\paragraph{Fitting the field}
In \cref{fig:supp_raw}, splitting on the raw visibility vectors, with one entry per landmark, gives slightly fewer atoms and a similar mean worst part~(3.48 against our 3.29 at 64 parts and 512 landmarks, $\times \metricScale$ as in Tab.~1).
Their dimension, however, grows with the number of landmarks, and so does the cost of every 2-means split.
The time to reach the atoms is thus on average 311 seconds per shape at 512 landmarks, against 12 to 13 seconds with the fitted field at every size, and up to 29 times longer on a single shape.

\begin{figure}[t]
\centering
\includegraphics[width=0.85\linewidth]{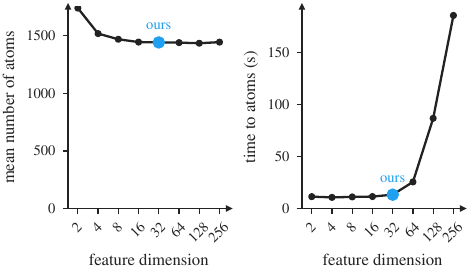}
\caption{%
\textbf{Feature dimension.} Mean number of atoms~(left) and time to reach them~(right, five shapes) against the feature dimension.
}
\label{fig:supp_dim}
\end{figure}

\paragraph{Feature dimension}
In \cref{fig:supp_dim}, from 2 to 256 dimensions, the atom count levels off at 16 to 32, and the time grows beyond 32, on average from about 12 to 185 seconds at 256.
We thus use 32, the largest before the time grows.

\section{Implementation details}
\label{sec:supp_impl}
We decimate the input to at most 100,000 faces, run every step on this working mesh, and map the parts back to the original mesh at the end.

\paragraph{Visibility field and atoms}
We draw 4,096 samples inside the shape and test on the GPU whether the segment between two samples stays inside the mesh.
To pick the 512 landmarks, we connect each sample to the samples it sees among its 32 nearest neighbors, and pick landmarks farthest-first along shortest paths in this graph.
A linear layer maps the 512 visibility bits of each sample to a 32-dimensional unit feature.
We fit it with the contrastive loss of Sec.~3.1, with one positive that the anchor sees and 256 negatives that it does not see, for at most 1,500 Adam steps, and carry the features from the samples to the faces of the mesh.
To form the atoms, each round splits the 32 parts with the largest error: a disconnected part into its pieces, any other part by 2-means on the face features.
We stop once every part has an error below 0.5\% of the longest side of the shape.

\paragraph{Merge and selection}
To measure the error of a hull quickly, we precompute 32,768 samples on the surface and a $129^3$ lattice of points outside the solid, each with its distance to the surface.
The error of a hull then comes from the deepest surface sample and the deepest lattice point inside it, and from the number of lattice points inside it.
The dynamic program of the selection runs on cheap lower bounds of the node errors, and we measure exactly only the nodes whose bounds leave the chosen cut undecided.

\paragraph{\methodnamenet}
\methodnamenet takes 32,768 points sampled on the surface with their normals, after scaling the shape to $[-1, 1]$, and bins them into a $128^3$ grid.
A 3D U-Net with 120 to 480 channels gives 4,096 shape tokens of width 768 at $16^3$ and a feature per point, which two attention layers turn into a 256-dimensional point code.
The slot decoder has 256 learned slot queries and 12 transformer decoder layers of width 768, for 192 million parameters in total.
Each slot predicts whether it is used and a 256-dimensional mask code, and each point takes the used slot whose mask code best matches its own code.
We label the 86,447 HY3D-Bench shapes with the parts of \methodname at its default number of parts~(Sec.~3), add 7,313 procedural shapes labeled by construction, and match parts to slots with a mask cross-entropy and Dice cost.
We train with AdamW at a learning rate of $10^{-4}$ with cosine decay and batches of 8 shapes for 400,000 steps on four NVIDIA H100 GPUs, which takes about two days.
To reach a requested number of parts, we repeatedly merge the pair of touching predicted parts that adds the least empty space per unit area of its hull.
\methodnamenet takes 0.27 to 0.41 seconds per shape on one NVIDIA RTX 5070 Ti GPU, this merge included.

\paragraph{HACD and HCA}
We implemented both methods from their papers~(Sec.~4.3).
Both start from one cluster per element and repeatedly merge the two adjacent clusters with the lowest cost, until the requested number of parts remains or no adjacent pair is left, and each part is the convex hull of its cluster.
Neither merges pieces that do not touch, so on PartObjaverse-Tiny both run on a watertight copy of the input~(Tab.~1).
HACD merges the triangles of the input simplified to 4,000 faces, with the cost $C/D + \alpha A$ of the merged cluster, where $C$ is the largest distance from its vertices to its convex hull along their normals, $D$ is the diagonal of the bounding box, $A$ is its squared perimeter over $4\pi$ times its area, and $\alpha = 0.005$.
It leaves a few flat parts of one or two triangles, which count toward its parts but have no volume to score.
HCA merges the tetrahedra of the input~(TetGen), with the cost of 1 plus the volume between the merged cluster and its convex hull, or, when that volume is zero, $(t_1^2 + t_2^2)/T^2$ for clusters of $t_1$ and $t_2$ tetrahedra out of $T$.

\begin{figure*}[p]
\centering
\sbox{0}{\includegraphics[width=0.96\textwidth]{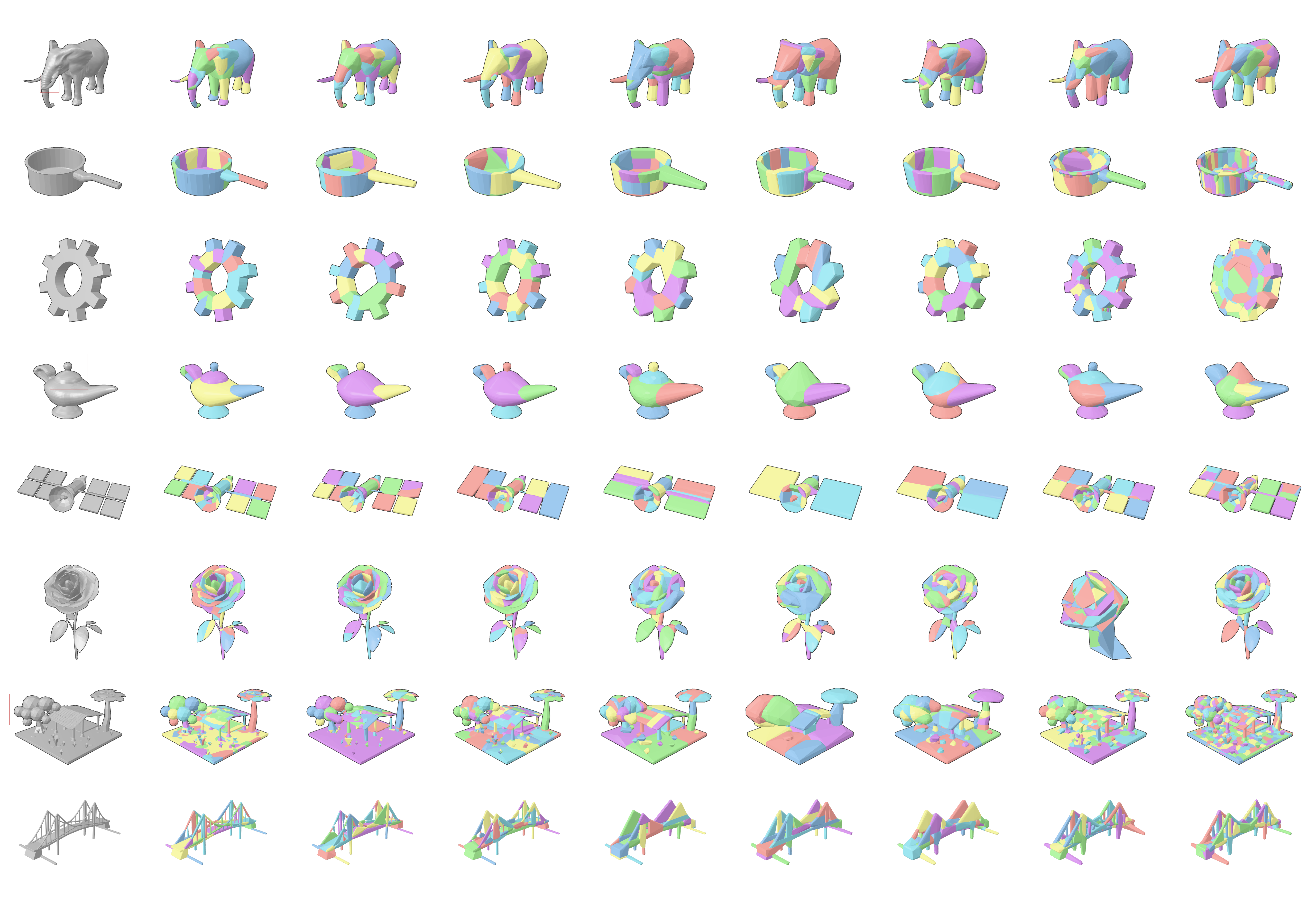}}
\begin{minipage}{\wd0}
\setlength{\unitlength}{\wd0}
\begin{picture}(1,0.03)
\scriptsize
\put(0.054913,0){\makebox(0,0)[b]{\strut Input}}
\put(0.162000,0){\makebox(0,0)[b]{\strut \textbf{\methodname}}}
\put(0.277457,0){\makebox(0,0)[b]{\strut \textbf{\methodnamenet}}}
\put(0.388728,0){\makebox(0,0)[b]{\strut LCD}}
\put(0.500000,0){\makebox(0,0)[b]{\strut CoACD}}
\put(0.611272,0){\makebox(0,0)[b]{\strut V-HACD}}
\put(0.722543,0){\makebox(0,0)[b]{\strut VisACD}}
\put(0.833815,0){\makebox(0,0)[b]{\strut HACD}}
\put(0.945087,0){\makebox(0,0)[b]{\strut HCA}}
\end{picture}\\[2pt]
\usebox{0}
\end{minipage}
\caption{%
\textbf{More qualitative comparisons} on shapes that the paper does not show.
Every method gets the same number of parts on each shape, and red boxes mark the regions where the methods differ most.
The interactive viewer shows these decompositions in 3D.
}
\label{fig:supp_results}
\vspace{8pt}
\includegraphics[width=0.96\textwidth]{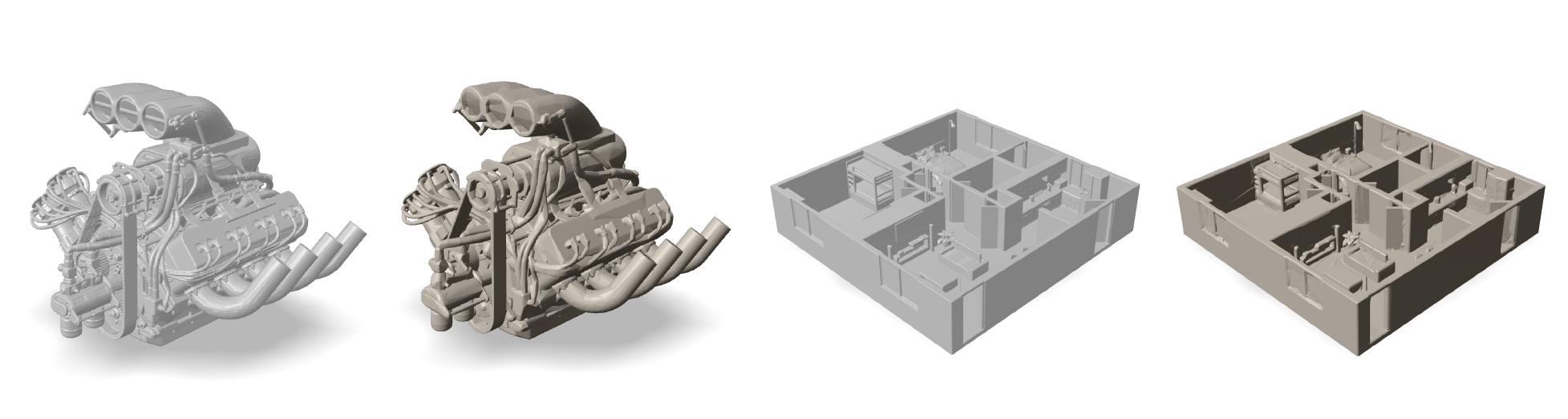}
\caption{%
\textbf{\methodname on complex shapes.} The input~(gray) and the parts of \methodname in one color~(brown), for an engine~(left) and an apartment floor~(right).
The parts follow fine details such as pipes and furniture.
}
\label{fig:supp_complex}
\end{figure*}

\end{document}